%% file: main.tex
\documentclass[11pt]{article}

\usepackage[final]{acl}

\usepackage{times}
\usepackage{latexsym}
\usepackage[T1]{fontenc}
\usepackage[utf8]{inputenc}
\usepackage{microtype}
\usepackage{inconsolata}
\usepackage{graphicx}

\usepackage{amsmath}
\usepackage{amssymb}
\usepackage{tikz}
\usepackage{pifont}             %
\usepackage[table]{xcolor}
\usepackage{tcolorbox}
\tcbuselibrary{breakable,skins}
\usepackage{enumitem}
\usepackage{booktabs}
\usepackage{array}
\usepackage{multirow}
\usepackage{xurl}               %

\input{commands}

\title{\oursystem{}: Bridging Mediation Gaps 
\\
in LLM-assisted
Source-Grounded Authoring}

\author{
  \textbf{Benjamin Lieber\textsuperscript{$\spadesuit$}},
  \textbf{Shmuel Amar\textsuperscript{$\spadesuit$}},
  \textbf{Ori Shapira\textsuperscript{$\clubsuit$}},
  \textbf{Amir David Nissan Cohen\textsuperscript{$\clubsuit$}},
\\
  \textbf{Yufang Hou\textsuperscript{$\heartsuit$}},
  \textbf{Sebastian Maximilian Dennerlein\textsuperscript{$\heartsuit$}},
  \textbf{Debanjana Kar\textsuperscript{$\heartsuit\diamondsuit$}},
  \textbf{Ido Dagan\textsuperscript{$\spadesuit$}}
\\
\\
  \textsuperscript{$\spadesuit$}Bar-Ilan University,
  \textsuperscript{$\clubsuit$}OriginAI,
  \textsuperscript{$\heartsuit$}IT:U Interdisciplinary Transformation University Austria,
  \textsuperscript{$\diamondsuit$}IBM
\\
  \small{\texttt{benjamin.lieber@biu.ac.il}, \texttt{shmulikamar@gmail.com}, \texttt{oris@originai.co}, \texttt{amirc@originai.co},}
\\
  \small{\texttt{yufang.hou@it-u.at}, \texttt{sebastian.dennerlein@it-u.at}, \texttt{debanjana.kar1@ibm.com}, \texttt{dagan@cs.biu.ac.il}}
}

\begin{document}
\maketitle

\input{00Abstract}
\input{01Introduction}
\input{03System}

\input{04UserStudy}

\input{05Results}
\input{02RelatedWork}
\input{06Conclusion}

\input{93Acknowledgements}
\input{92Ethics}

\setlength{\emergencystretch}{1em} %
\bibliography{custom}

\appendix
\input{99Appendix}

\end{document}

%% file: commands.tex
\IfFileExists{comments-commands.tex}{\input{comments-commands}}{}

\newcommand{\dotplanned}{$\bullet$}
\newcommand{\dotunplanned}{$\circ$}
\newcommand{\dotfull}{\textcolor{green!60!black}{$\bullet$}}
\newcommand{\dotpartial}{\textcolor{orange}{$\bullet$}}
\newcommand{\dotnone}{\textcolor{red}{$\bullet$}}

\newcommand{\iconaligned}{\tikz[baseline=0pt, x=0.036em, y=0.036em,
  line width=0.065em, line cap=round, line join=round]{
  \draw (16,21)--(20,17)--(16,13); \draw (20,17)--(4,17);
  \draw (8,3)--(4,7)--(8,11);      \draw (4,7)--(20,7);}}

\def\oursystem{\textsc{WriTrace}}

\definecolor{callout}{HTML}{7C3AED}
\newcommand{\callout}[1]{\textcolor{callout}{\ding{\numexpr181+#1\relax}}}

\definecolor{tabhead}{HTML}{C6DDD4}
\definecolor{tabsub}{HTML}{EAF5F0}

\definecolor{paneSources}{HTML}{FFEBC2}
\definecolor{paneMap}{HTML}{D2F1EB}
\definecolor{paneCanvas}{HTML}{D8E7FC}
\definecolor{paneChat}{HTML}{E3E6EA}
\DeclareRobustCommand{\panehl}[2]{{\setlength{\fboxsep}{1pt}\colorbox{#1}{\strut #2}}}

%% file: comments-commands.tex
\newcommand{\note}[1]{}
\newcommand{\BL}[1]{}
\newcommand{\SA}[1]{}
\newcommand{\OS}[1]{}
\newcommand{\ID}[1]{}
\newcommand{\YH}[1]{}
\newcommand{\SD}[1]{}
\newcommand{\DK}[1]{}
\newcommand{\ATTN}[1]{}
\def\XXX#1{}

%% file: 00Abstract.tex
\begin{abstract}
Writing is increasingly performed with the assistance of large language model (LLM) agents.
In source-grounded writing, these agents mediate the whole path from sources to draft, reading the sources, selecting content and writing it, so writers engage with synthesized prose rather than primary sources. This erodes their knowledge of the sources, obscures control over what enters the draft, and reduces the author's trust in the accuracy of both content and citations.
To bridge these mediation gaps, we present \oursystem{}, a source-grounded writing system built around a shared, editable \emph{content map}.
Its hierarchical, passage-linked bullets, co-edited by the writer and the agent, support writers' source knowledge, control over the information flow, and trust, keeping all content traceable across the sources, the content map and the draft.
In a within-subjects user study ($N=14$) against a chat-and-canvas baseline, participants preferred \oursystem{} and reported greater knowledge of the sources, control, and trust, while texts written with \oursystem{} covered 39\% more of the vital source content, at no significant cost in usability or coherence.
A live demo is available at \url{https://writrace-demo.up.railway.app} (video: \href{https://writrace-demo.up.railway.app/video}{\nolinkurl{/video}}).
\end{abstract}

%% file: 01Introduction.tex
\section{Introduction}
\label{sec:intro}

\begin{figure*}[t]
  \centering
  \includegraphics[width=\textwidth]{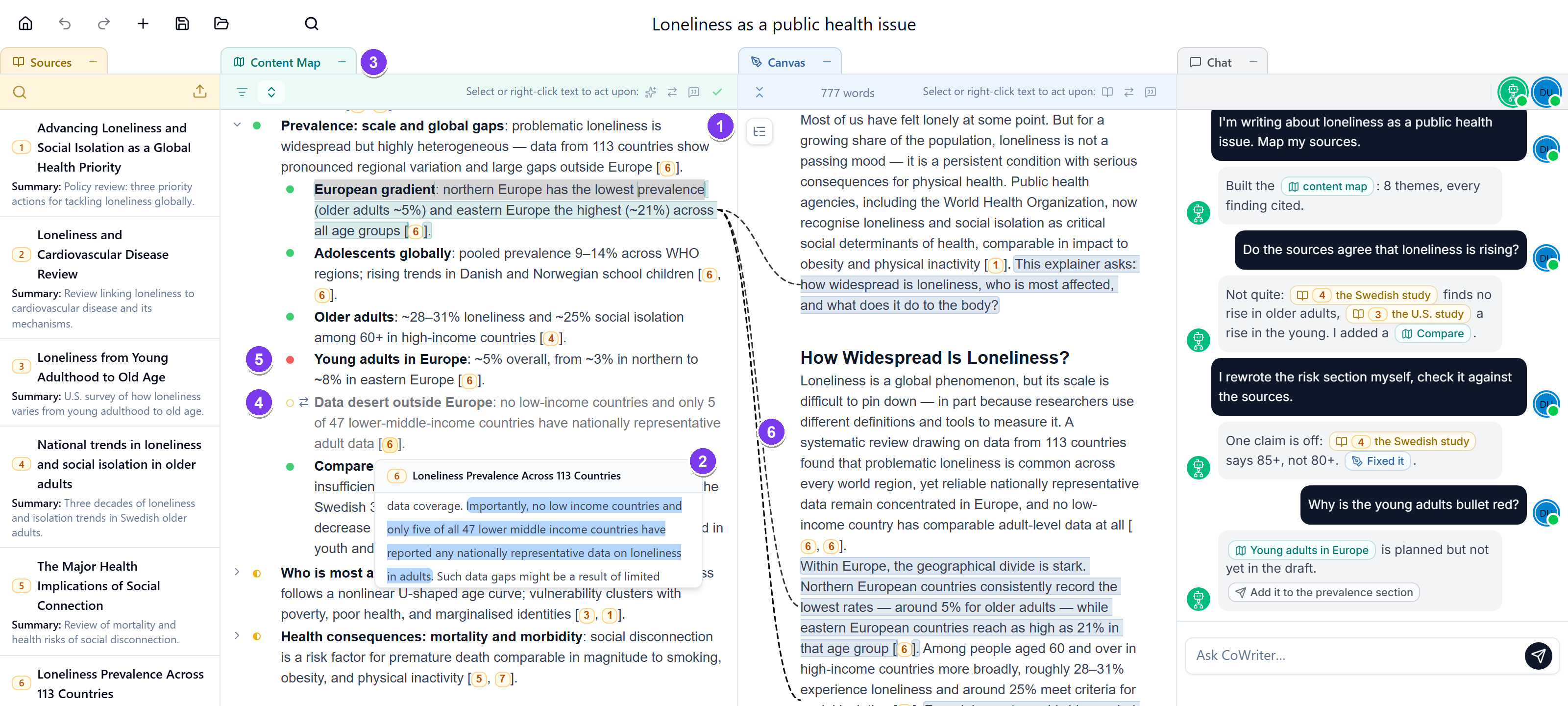}
  \caption{Our system during a writing session. From left to right: the \panehl{paneSources}{source reader}, the \panehl{paneMap}{content map}, the \panehl{paneCanvas}{canvas} (the document draft) and the \panehl{paneChat}{chat}. Each bullet carries a dot: filled (\dotplanned) bullets are selected for the draft, hollow (\dotunplanned) ones are not, and the dot's color shows how much of the bullet the current draft covers (green \dotfull{} = full, yellow \dotpartial{} = partial, red \dotnone{} = not covered). \emph{Show aligned spans} links a bullet to the parts of the draft that cover it (dashed ribbons). Hovering over a citation chip shows the cited source passage.  Numbers mark the functionalities of \S\ref{sec:design}.}
  \label{fig:screenshot}
\end{figure*}

Writing is among the most common uses of large language models (LLMs) \citep{NBERw34255}.
Yet writing from sources, as in literature reviews, journalism, and scientific communication, goes beyond documenting information: writing is an intertwined, goal-directed cognitive process in which planning, drafting, and revising recur throughout composing \citep{flower1981cognitive}, and through which authors select relevant source claims and reconcile findings across sources \citep{spivey1989readers}.
As users increasingly delegate reading, synthesis, and drafting to LLM-based agents, which now carry out long-running, multi-step research and writing tasks 
\citep{yang2025adoption,anthropic2026cadences,openaideepresearch,shao2024storm}, the model shifts from a passive assistant to an active \emph{mediator}; it stands between the writer and the whole path from sources to draft, reading the sources, deciding what goes in, and writing and citing it, so that writers often engage with each of these stages only through the agent's output.

Recent work identifies three interrelated deficiencies that this mediation introduces to source-grounded authoring, which we call \emph{mediation gaps} and aim to bridge: writers end up knowing less about the sources, controlling less of what enters the draft, and being less able to trust and verify it.
First, \textbf{loss of source knowledge}: relying on fluent LLM-generated syntheses rather than the sources themselves reduces engagement with the sources and leads to shallower knowledge \citep{melumad2025experimental,stadler2024cognitive}. Moreover, LLMs often omit relevant findings when synthesizing across multiple documents \citep{laban-etal-2024-summary}, leaving authors unable to see key source content excluded from the draft \citep{martinboyle2026papertrail}.
Second, \textbf{reduced control over information flow}: the LLM mediator, rather than the author, largely decides which source content enters the draft and how \citep{huang-etal-2026-answer,venkit2025search}, steering which ideas the text covers without writers noticing \citep{jakesch2023cowriting,bhat2026reactive}, even though writers want to retain control over what source information to use \citep{nishal2026helping}.
Third, \textbf{limited trust and verifiability}: 
while LLMs continue to hallucinate and produce inaccurate or unsupporting citations \citep{wu2025sourcecheckup,asai2026openscholar,venkit2026deeptrace},
human authors remain accountable for the correctness of the document's citations and attributions \citep{aclethicspolicy,sakai-etal-2026-hallucitation}.
Yet, LLM agents do not provide sufficiently efficient verification means, often generating coarse document-level citations that are costly to verify \citep{slobodkin-etal-2024-attribute,venkit2025search}, leading authors to frequently skip verification \citep{sakai-etal-2026-hallucitation,martinboyle2026papertrail,ding2025citations}.

Existing agentic writing systems do not sufficiently address these issues: in chat-and-canvas assistants, plans made in conversation get buried in the chat history \citep{chatgptcanvas,claudeartifacts}, as LLMs lose track of requirements spread across turns \citep{laban2026llms}. Systems that do offer source overviews or outlines keep them disconnected from the draft \citep{notebooklm,jiang2024costorm,chao-etal-2025-llmxmapreduce} (\S\ref{sec:related}).
We propose \oursystem{}, a collaborative source-grounded writing system whose three design goals target directly and holistically the above three mediation gaps (\S\ref{sec:goals}).
Its core is a hierarchical bullet-style \emph{content map}, co-edited by the writer and the agent,
which advances all three goals in a single component (Figure~\ref{fig:screenshot}). Its bullets synthesize the source content relevant to the writing topic, grouped by themes that cut across the sources. It provides a structured, passage-linked overview of the primary texts, giving writers a wider view of the sources than the draft and the conversation with the agent alone provide, and building their \emph{knowledge} of potentially relevant source information. Next, it lets writers select source content for inclusion, steer the agent and track the flow of the selected content between sources, content selections and draft, thus supporting their \emph{control} over the information flow. Finally, it provides span-level citations, further supporting \emph{trust} and verification. 

We evaluated \oursystem{} against a chat-and-canvas baseline powered by the same agent in a 
within-subjects user study (N=14), in which participants wrote scientific blog posts from eight academic papers.
Participants preferred \oursystem{} and reported greater \emph{knowledge} of the sources, stronger \emph{control} over the information flow, and higher \emph{trust} in the output, and their texts covered 39\% more of the vital source content, at no significant cost in usability, cognitive load or coherence.

Overall, our contributions are threefold: (1)~the novel  \emph{content map}-centered functionality of \oursystem{}, which addresses the three mediation gaps of LLM-mediated source-grounded authoring
(\S\ref{sec:system}); 
(2) a user study design and evaluation protocol that 
tests whether the mediation gaps are bridged and measures the system's overall effect across the writing process and final output, applied in an exploratory 
within-subjects study; and (3)~a live demo of the system.

%% file: 03System.tex
\section{System Overview}
\label{sec:system}

\subsection{Design Goals}
\label{sec:goals}

To bridge the three mediation gaps (\S\ref{sec:intro}), we set ourselves three design goals:
\begin{enumerate}[label={\textbf{\Alph*.}},leftmargin=1.05em,labelsep=0.2em,nosep,itemsep=2pt]
  \item \textbf{Source knowledge:} Increase users' \textbf{knowledge and understanding} of relevant source content.
  \item \textbf{Control:} Give users better \textbf{control over the information flow} from the sources into the document, while \textbf{choosing} which source content goes in, \textbf{steering} the agent toward it and \textbf{monitoring} which selected content the draft covers.
  \item \textbf{Trust:} Increase users' \textbf{trust} in the output, in both its \textbf{content} and its \textbf{citations}, by letting them verify both against the sources at every step.
\end{enumerate}

\subsection{System Design}
\label{sec:design}

We designed \oursystem{} to achieve the three goals of \S\ref{sec:goals}. We refined this design through four pilot rounds before the study.
Like common source-grounded writing assistants~\citep{chatgptcanvas,claudeartifacts,geminicanvas,notebooklm,shao2026collaborative}, our system has a source reader, a canvas for the draft and a chat with the agent (Figure~\ref{fig:screenshot}). Its core addition is the content map, which sits between the sources and the draft. Both the user and the agent read and edit it, so it serves as their shared workspace for representing the source content. By integrating the source digest, content selection, and flow tracking into a single component, the interface remains simple while allowing users to move fluidly between source exploration, content selection, and drafting, reflecting that source-grounded writing is an iterative process~\citep{flower1981cognitive}. We describe its functionalities below, each with the goals it serves (in parentheses).

\paragraph{\callout{1} A structured digest of relevant source content (source knowledge).}
Initially, the content map provides a structured digest of the relevant source content, supporting users while they explore it. It consists of source-grounded bullets that synthesize the source content relevant to the writing topic, grouped by themes that cut across the sources~\citep{spivey1989readers,hirsch2021ifacetsum}. This simple structure serves several purposes: it helps users grasp and focus on the relevant content, including content that recurs across sources. They can jump from any bullet to the exact source sentences it cites, collapse bullets for a high-level overview, or expand them into sub-bullets to drill down into a specific theme~\citep{shapira2017interactive,christensen-etal-2014-hierarchical}.

\paragraph{\callout{2} 
Span-level citations (source knowledge, trust).}
Each bullet carries citation chips that preview the cited source sentences on hover and jump to them in the source reader on click. The canvas cites source spans rather than whole documents, making facts faster to verify~\citep{slobodkin-etal-2024-attribute} and keeping the source text one click away.

\paragraph{\callout{3} A shared, editable map (source knowledge, control, trust).}
Both the user and the agent can add, delete, rephrase, merge and restructure bullets, so the map is a representation both sides can inspect and edit~\citep{horvitz1999principles,heer2019agency}. The map can also hold dedicated note bullets, to collect gaps, comparisons, open questions and other insights as the user's understanding grows. The agent's edits to the map and the canvas appear as diffs that the user reviews before accepting~\citep{laban2024beyond,zhang2026treewriter}, so the writer stays in control of both.

\paragraph{\callout{4} Content selection (control).}
Once users have mapped the relevant source content, they select the content that should go into the document by marking bullets for inclusion. These source-grounded bullets stay linked to the draft as it is written. Content selection is thus the first step of planning, while the document's outline is later planned in the canvas. The agent sees the selected bullets and their citations on every turn and drafts toward them, so the selection steers the agent without the user having to spell it out verbally in the chat.

\paragraph{\callout{5} Live coverage tracking (control).}
As the draft develops, each selected bullet's dot turns green (\dotfull), yellow (\dotpartial) or red (\dotnone) as the draft covers it fully, partly or not yet, updating live as either side edits, so users see at a glance what is still missing. The agent sees the same status on every turn and works toward the missing content.

\paragraph{\callout{6} Aligned spans (control, trust).}
The \emph{Show aligned spans} functionality (\iconaligned) links the content map and the canvas, by drawing ribbons from a bullet to the draft spans that cover it. Where SummHelper~\citep{slobodkin2023summhelper} aligns a generated summary with its source, our alignments link the map to a draft that both the user and the agent keep editing, and update live with every edit.

\paragraph{Information traceability (control, trust).}
Together, span-level citations (\callout{2}), flow tracking (\callout{5}) and aligned spans (\callout{6}) keep all content traceable in both directions: for any span in any pane, the user can see the spans aligned with it in the other two panes. To keep these links up to date as both sides edit, a background flow tracker aligns the panes with an LLM and then updates the alignments incrementally, matching new and changed sentences by embeddings and falling back to the LLM only where needed (Appendix~\ref{app:implementation}).

%% file: 04UserStudy.tex
\section{User Study}
\label{sec:study}

We designed a within-subjects study to test whether our system meets our design goals (\S\ref{sec:goals}), comparing it with a chat-and-canvas baseline.

\paragraph{Writing tasks.}
We targeted a realistic source-grounded writing scenario under controlled conditions to ensure a fair comparison between the systems.
Each task consisted of a topic, eight relevant, recently published academic papers, and a set of writing instructions.
We selected two topics---\textit{social conformity} and \textit{procrastination}---accessible to participants from varied academic backgrounds.
Participants were instructed to write a 1,000--1,500-word popular-science blog post for curious, university-educated readers without specialist knowledge, which provides background on the topic, synthesizes the main findings across sources, incorporates the author's own perspective, and cites every non-trivial fact.

\paragraph{Systems.}
For a controlled comparison, we ran the baseline in the same environment as \oursystem{}, with identical tools for reading the sources and editing the canvas. The baseline was a chat-and-canvas assistant over the sources with document-level citations; it lacked the content map and its traceability functionalities: span-level citations, flow tracking and aligned spans. Both systems used Claude Sonnet~4.6 with the writing task as initial context.

\paragraph{Participants and procedure.}
We recruited 14 Master's and PhD students from two universities in two countries who had experience writing multi-page academic documents in English, 13 of whom used AI tools for writing at least weekly.
Participants first attended a 1.5-hour Zoom orientation introducing both systems, including 15 minutes of practice with each.
Participants then had 24 hours to start their two 90-minute writing sessions, one per system. System and topic order were counterbalanced, with half of the participants starting with \oursystem{}.
Each session was followed by a post-session questionnaire, and participants concluded with a comparative questionnaire.
Session logs showed that all participants engaged actively with the task in both sessions.

\paragraph{Evaluation.}
\label{sec:evaluation}

To test whether \oursystem{} meets each design goal, we assessed authors' experience through questionnaires, and the final documents through established metrics (Appendix~\ref{app:evaluation}).
After each writing session, participants rated the system they had used on a 1--7 scale for \textit{usability}, with four items adapted from the System Usability Scale (SUS-short; \citealp{brooke1996sus}), and for \textit{cognitive load}, with the raw NASA-TLX without the physical-demand item~\citep{hart1988tlx,hart2006tlx}.
In addition, for \oursystem{} they rated the usefulness of each \textit{content-map functionality} on a 1--5 scale.
At the end of the study, a comparative questionnaire asked them to compare the two systems on a scale from $-3$ (baseline much better) to $+3$ (\oursystem{} much better) across four constructs of several questions each: \textit{overall preference}, \textit{source knowledge}, \textit{control} and \textit{trust}.
We report the mean rating per construct (Cronbach's $\alpha$ from 0.68 to 0.83; \citealp{cronbach}).

As the system's overall effect on the final document, we measured its \textit{coverage}: how much of the \textit{vital} source content, i.e., the content the writing task calls for most, the text covers. We adapted AutoNuggetizer \citep{pradeep2025nugget}: we extracted \textit{information nuggets} \citep{voorhees-2003-evaluating-answers} from the sources, labeled \textit{vital} if a good document about the topic is likely to state them and \textit{okay} if they are helpful but not necessary, and measured nugget recall (for details, see Appendix~\ref{app:nuggets}).
For \textit{trust}, we measured faithfulness with FActScore \citep{min-etal-2023-factscore} (Appendix~\ref{app:faithfulness}) and citation quality with DEER \citep{han2026deer}. For \textit{coherence}, we scored the texts on a 1--5 scale with G-Eval \citep{liu-etal-2023-g}, adapting its steps to a blog post and averaging two LLM judges.

%% file: 05Results.tex
\section{Results}
\label{sec:results}

\begin{figure}[t]
  \centering
  \includegraphics[width=\columnwidth]{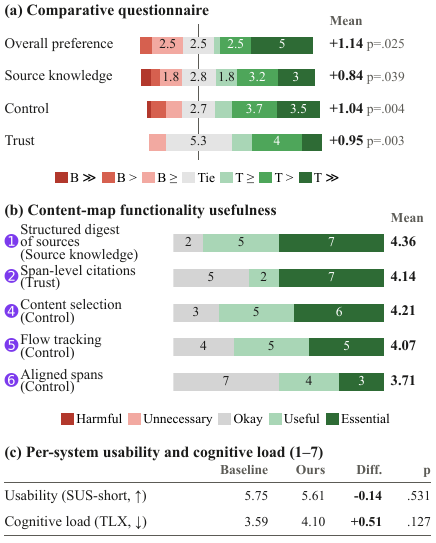}
  \caption{Questionnaire results ($n=14$). (a)~Comparative questionnaire, from B~$\gg$ (baseline much better) to T~$\gg$ (our system much better): share of participants per answer, averaged over each construct's questions (counts inside the bars), with the mean ($[-3, +3]$) and its $p$-value. (b)~Usefulness of the content-map functionalities, numbered as in \S\ref{sec:design}, with the design goal each mainly serves. (c)~Per-system usability (SUS-short; higher is better) and cognitive load (raw NASA-TLX; lower is better) on a 1--7 scale: means, difference (ours minus baseline) and paired $p$. Questions and Cronbach's $\alpha$: Table~\ref{tab:app-questionnaires} (Appendix~\ref{app:questionnaires}).}
  \label{fig:questionnaire}
\end{figure}

\input{Tables/results_output}

Figure~\ref{fig:questionnaire} shows the questionnaire results and Table~\ref{tab:output} the output metrics of the final texts. Since texts written with our system were slightly longer (1,552 vs.\ 1,410 words, $p=.03$), we report citation and faithfulness metrics as shares of the text's claims or atomic facts, and coverage also per word. All tests are paired (Appendix~\ref{app:evaluation}). We first report the results per design goal, then the texts' coverage of vital source content and our system's costs.

\paragraph{Source knowledge.}
Participants stated they knew the sources better with our system ($+0.84$, $p=.039$; Figure~\ref{fig:questionnaire}a). For example, P14, who in the baseline session ``massively relied on the AI agent for information summarization'', found the content map ``way more useful'' and noted that ``having lots of sources and limited time was frustrating in both cases, but the content map was a help''. A pilot participant also found the map ``crucial to understanding the full picture of the materials provided''.

\paragraph{Information flow control.}
Participants reported more control over the information flow with our system ($+1.04$, $p=.004$; Figure~\ref{fig:questionnaire}a), including, marginally, over the information covered in the canvas ($+1.14$, $p=.051$; Table~\ref{tab:app-questionnaires}). They also used the map to choose and steer throughout: 12 of 14 toggled bullets for inclusion (median 17 times per session), selecting about half of the map's bullets overall (49\%), and 12 of 14 revealed aligned spans (median 7 times). Most participants rated each content-map functionality useful or essential (Figure~\ref{fig:questionnaire}b). P1, for example, used the map ``to see and check what is covered\dots\ and especially select what you want to cover'', and found that it gave ``more entry points of how to steer'' the agent.

\paragraph{Trust.}
Participants trusted the outputs of our system more ($+0.95$, $p=.003$; Figure~\ref{fig:questionnaire}a), most clearly in verifying whether citations were accurate ($+1.14$, $p=.009$; Table~\ref{tab:app-questionnaires}). In the outputs, more claims in our system's texts were supported by their citations (79\% vs.\ 74\%, $p=.037$; Table~\ref{tab:output}; Appendix~\ref{app:citations}), and few content-map bullets were unsupported by the source sentences they cite (2.6\%; Appendix~\ref{app:results}). Participants also rated the span-level citations highly (mean 4.14 of 5; Figure~\ref{fig:questionnaire}b). Conversely, P13 found that the baseline ``only linked a claim to the general source and not to a specific location within the source'', although ``sources were very long and we had time restrictions''.

\paragraph{Source coverage and costs.}
Texts written with our system covered more of the vital source content, i.e., of the main findings the writing task asked for (\S\ref{sec:evaluation}): vital-nugget recall rose from 0.21 to 0.29 ($+39\%$, $p<.001$; higher for 12 of 14 participants), also per word (164 vs.\ 132 words per covered vital nugget, $p=.01$; Table~\ref{tab:output}), while coverage of less central content did not change (0.11 vs.\ 0.12, $p=.62$). The low absolute values are expected, since a 1,500-word post can cover only part of the roughly 42 vital nuggets per topic. Interestingly, participants did not perceive this coverage difference, rating their texts' coverage about the same in both systems (5.07 vs.\ 5.33, $p=.43$; Appendix~\ref{app:questionnaires}). 
This may suggest that when using the baseline system, without broader information exposure as provided by the content map, authors were not aware of additional vital information in the sources.
These gains came at no significant cost. Usability did not differ (5.75 vs.\ 5.61, $p=.53$), and cognitive load was somewhat, though not significantly, higher with our system (3.59 vs.\ 4.10, $p=.13$; Figure~\ref{fig:questionnaire}c), which is unsurprising given the richer interface and the time limits. Coherence did not differ either (4.36 vs.\ 4.43, $p=.70$; Table~\ref{tab:output}; Appendix~\ref{app:coherence}).

Overall, the authors' own assessments, along with objective measures of their sessions and texts, empirically support all three design goals.

%% file: Tables/results_output.tex
\begin{table}[t]
  \centering
  \small
  \setlength{\tabcolsep}{1.5pt}
  \begin{tabular}{@{}lrrr@{}}
    \toprule
    Metric & Baseline & Ours & $p$ \\
    \midrule
    \multicolumn{4}{@{}l}{\emph{Trust: faithfulness and citations}} \\
    \quad Faithfulness: facts supported & 0.87 & 0.88 & .51 \\
    \quad Claims supported by their citations & 0.74 & 0.79 & .04 \\
    \midrule
    \multicolumn{4}{@{}l}{\emph{Overall output and costs}} \\
    \quad Vital source content covered & 0.21 & 0.29 & <.001 \\
    \quad Words per covered vital nugget ($\downarrow$) & 164 & 132 & .01 \\
    \quad Coherence (1--5) & 4.36 & 4.43 & .70 \\
    \bottomrule
  \end{tabular}
  \caption{Output metrics of the final texts (means, $n=14$; paired tests). Metrics are defined in \S\ref{sec:evaluation}.}
  \label{tab:output}
\end{table}

%% file: 02RelatedWork.tex
\section{Related Work}
\label{sec:related}

\input{Tables/related_comparison}
\paragraph{Agentic collaborative-writing systems.}
LLM agents for writing assistance are largely built around a chat-and-canvas paradigm popularized by commercial systems \citep{chatgptcanvas,claudeartifacts}. In these tools, the content plan stays implicit in the chat or in free-form documents, neither grounded in the sources nor linked to the draft. Among research systems, Script\&Shift \citep{siddiqui2025script} lets writers develop their text in modular blocks with LLM helpers and compile them into a document, but the writer builds this structure block by block, with no overview of what the sources contain and no indication of which source content the document covers. Co-STORM \citep{jiang2024costorm} organizes retrieved information into a mind map as users follow and occasionally steer a conversation among LLM agents, and then turns the map into a cited report, but users steer only the conversation, not the map or the report. Most closely related to \oursystem{} is TreeWriter \citep{zhang2026treewriter}, an editable tree whose nodes hold the writer's outline together with the draft prose compiled from them, with outline and prose synced in both directions. Unlike our map, it holds no source content and checks consistency only on request. Overall, these systems pursue objectives different from bridging the mediation gaps, which we pursue: none offers a plan made of source content that the user selects from and edits together with the agent, and that continuously tracks which of it the evolving draft covers.

\paragraph{Source knowledge, control, and trust.}
Beyond writing systems, our components also draw on adjacent work, grouped here by design goal (\S\ref{sec:goals}). To support \emph{source knowledge}, our hierarchical, passage-linked map builds on hierarchical and interactive multi-document summarization \citep{christensen-etal-2014-hierarchical,shapira2017interactive,hirsch2021ifacetsum} and on visual sensemaking representations \citep{suh2023sensecape,jiang2023graphologue,notebooklm}. To support \emph{control over information flow}, we adapt user-guided content selection prior to generation, such as highlighting source passages \citep{slobodkin2023summhelper} or choosing bullets from an LLM-generated outline of a paper \citep{radensky2025papers}, extending it to multiple sources. For steering and monitoring, we draw on editable plans of task execution steps that users review, adjust and track as the agent executes them \citep{feng2026cocoa,notionplanmode,claudecode}, whereas our map plans content, and live flow tracking shows which of it the draft currently covers. Finally, to support \emph{trust}, our span-level citations follow work on attributed text generation \citep{gao-etal-2023-enabling,slobodkin-etal-2024-attribute}, which deep-research systems now apply to full reports \citep{shao2024storm,asai2026openscholar,openaideepresearch}. Yet subsequent evaluation finds many of their claims unsupported by the cited sources \citep{venkit2026deeptrace,hirsch-etal-2026-agent}, leaving verification of the finished text to readers, possibly aided by post-hoc checkers \citep{mishra2024finegrained}. \oursystem{} instead keeps verification continuous during authoring through bidirectional information traceability: our span-level citations and aligned spans link sources, content map and draft.

%% file: 06Conclusion.tex
\section{Conclusion}
\label{sec:conclusion}

We presented \oursystem{}, centered around a content map --- a shared workspace between the sources and the draft in which the user and the agent explore the sources, select the content that goes into the draft and track its flow. A within-subjects study showed that \oursystem{} supported all three design goals, targeting major mediation gaps in AI-assisted writing, while outputs covered substantially more vital source content at no significant cost. 
Participants actively curated the map rather than delegating selection, suggesting that writing assistants should make content selection an explicit, shared, source-grounded object instead of leaving it implicit in the chat. Future work would include deployment with real-life use, on varied domains beyond academic-based writing.

%% file: 93Acknowledgements.tex
\section*{Acknowledgements}

We used generative AI to develop the system, analyze the data and draft the paper. The authors reviewed all of its output and take full responsibility for the content.

%% file: 92Ethics.tex
\section*{Ethical Considerations}

The study was approved by the Human Subjects Institutional Review Board (HSIRB) of Bar-Ilan University and reviewed by the Preliminary Research Ethics Committee (REC) of IT:U. Participants signed an informed consent form, which was also read aloud at the orientation, and could withdraw at any time. They were told that the system logs their interactions, including keystrokes, exchanges with the agent, document views and timing, for the analysis, and that the logs would not be used to evaluate them personally. We report results under anonymized participant IDs, and the recordings are kept confidential and used for research only. Participants were compensated for their time at their institution's standard rate for study participation.

Writing with an LLM agent carries the risk that writers over-trust its text and citations. Our system's citations point to short source passages to make checking easier, but they do not guarantee that a claim is supported, and writers remain responsible for verifying the text they publish.

%% file: 99Appendix.tex
\section{System Implementation Details}
\label{app:implementation}

\paragraph{Architecture.} The system is a web application deployed on Railway.\footnote{\url{https://railway.com}} It is available as a hosted demo for research use; its code is not released. The canvas and the content map are shared documents, live-synced with Yjs between the browser and the agent \citep{10.1007/978-3-319-19890-3_55}, so the user and the agent can edit them concurrently. The agent edits a pane by searching for the text it wants to change and replacing it, and its edits are shown to the user as diffs. Each source paper is converted to markdown and split into numbered sentences. A citation in the content map or the canvas points to a sentence range in one source (e.g., S5--7).

\paragraph{Models.} In the user study, the chat agent in both systems was Claude Sonnet~4.6 with low reasoning effort and default temperature. All background LLM calls (flow tracking and span alignment) used GPT-5.4 with low reasoning effort.

\paragraph{Flow tracking and aligned spans.} Traceability requires a many-to-many alignment between the map and the draft that updates live as the user and the agent edit both, without blocking either. A background flow tracker keeps this alignment and the coverage up to date incrementally. Initially, it aligns the two panes from scratch with an LLM. After edits, it keeps the alignments of unchanged sentences, recognized by content hash so that moved sentences keep them without any model call. New and changed sentences are first aligned by embedding similarity (all-MiniLM-L6-v2; mutual top-3 neighbours with cosine similarity $\geq 0.45$). Sentences without such a match go to one LLM call per pane, and if more than half of all sentences have changed, the tracker aligns from scratch instead. After each alignment, a separate LLM call judges each selected bullet's coverage of the whole draft as full, partial or none, so it reruns whenever the draft changes. Updates run 1.5\,s after the user stops editing and after each agent turn, one at a time, with edits made during an update batched into a follow-up update. In the study, an update took a median of 7.6\,s (interquartile range 4.0--12.6\,s), running in the background.

\paragraph{Agent.} On every turn, the agent receives its system prompt, the content map with the selection and coverage state, the chat history and any context the user added from the other panes. Its tools list and read the sources, read and edit the canvas, and read and edit the content map; the baseline agent has the same tools without the content-map ones.

\section{Additional Evaluation Details}
\label{app:evaluation}
\input{Tables/appendix_questionnaires}

\paragraph{Questionnaires.}\label{app:questionnaires}
Table~\ref{tab:app-questionnaires} lists the comparative items behind the constructs we report. Perceived coverage was the mean of three per-system items, e.g., ``I am confident that my final document covers the content relevant for the subject of the written article''. Usability and perceived-coverage items used a 7-point agreement scale (\emph{Strongly disagree} \ldots\ \emph{Strongly agree}), and NASA-TLX items a 1--7 scale from \emph{Very low} to \emph{Very high} (for performance, from \emph{Perfect} to \emph{Failure}). Comparative items referred to \emph{System~A} and \emph{System~B} (first and second session) on a 7-point scale (\emph{System~A much more} \ldots\ \emph{Tied/no preference} \ldots\ \emph{System~B much more}), recoded to $-3$ to $+3$ with positive values favoring our system. Functionality usefulness (``Please rate the following content-map features'') was rated from 1 to 5: \emph{Harmful}, \emph{Unnecessary}, \emph{Okay}, \emph{Useful}, \emph{Essential}.

\paragraph{Coverage.}\label{app:nuggets}
We followed AutoNuggetizer~\citep{pradeep2025nugget} with three adaptations to our setting. First, the query was the full writing task. Second, since AutoNuggetizer's single pass with a 30-nugget cap leaves only about four nuggets per source, we extracted up to 15 nuggets from each source, and a further call merged duplicates across sources. Third, we prompted Claude Sonnet~5 to extract specific, checkable findings rather than themes. The vital/okay labels used AutoNuggetizer's labeling prompt. This gave 110 and 117 nuggets per topic, of which 43 and 42 were vital. Claude Sonnet~5 and GPT-5.4 each scored every text's support of every nugget (1, 0.5 for partial support, or 0), agreeing on the exact label for 85\% of the nuggets and on support vs.\ no support for 95\%; we averaged the two. Over all nuggets, recall was 0.15 in the baseline and 0.18 with our system ($p=.02$).

\paragraph{Citations.}\label{app:citations}
We ran DEER~\citep{han2026deer} as published, with its prompts and GPT-5-mini. Our only changes were JSON output, mapping our span-level citations to document-level references, and local copies of the cited papers. DEER classifies where each claim's citation is (A: in the same sentence; B: elsewhere in the same paragraph or section; C: in an earlier paragraph or section; D, E: none needed; F: no identifiable source) and verifies every A--C claim against the whole document it cites. With our system, more claims carried their own citation (0.30 vs.\ 0.55 of the claims that need a source, $p<.001$), and more claims were supported by their citations (0.74 vs.\ 0.79, $p=.037$). Within each class, support did not differ significantly between the systems. LongCite citation recall~\citep{zhang-etal-2025-longcite}, with our judge and document-level evidence, agrees (0.70 vs.\ 0.79, $p=.006$).

\paragraph{Faithfulness.}\label{app:faithfulness}
Following FActScore~\citep{min-etal-2023-factscore}, Claude Sonnet~5 labeled every sentence of the final texts as factual, interpretive or other, and split each factual sentence, with its citations stripped and the previous sentence as context, into atomic facts (2,681 over the 28 texts). Unlike FActScore, which checks facts against a single knowledge source, it judged each fact against all eight sources of the topic, with our own verification prompt, as supported, contradicted or not found; GPT-5.4 re-checked 7 texts (741 facts) and agreed on 91\%. The share of supported facts was 0.87 in the baseline and 0.88 with our system ($p=.51$), non-inferior at a margin of 0.05 ($p=.003$).

\paragraph{Coherence.}\label{app:coherence}
We adapted G-Eval~\citep{liu-etal-2023-g} to the blog-post task. Instead of letting the judge generate its own evaluation steps, we fixed them: the judge reads the whole post with only coherence in mind, answers a four-item checklist (throughline, focused sections, transitions, opening and ending), and then gives a 1--5 score with fixed anchors. Citations were removed, and the judge was told to ignore coverage, accuracy and length. We averaged the scores of Claude Sonnet~5 and GPT-5.4.

\paragraph{Statistical tests.} All comparisons are within-subjects over the 14 participants. For each measure we computed the per-participant difference (ours minus baseline) and used a paired $t$-test, or a Wilcoxon signed-rank test when the differences were strongly skewed or heavy-tailed ($|\text{skew}|\geq 2$ or $|\text{excess kurtosis}|\geq 7$), applying the same rule to every measure. All $p$-values are two-sided and uncorrected for multiple comparisons. For faithfulness we also tested non-inferiority with a one-sided test of the difference against a margin of $-0.05$.

\section{Additional Results}
\label{app:results}

\paragraph{Content-map quality.} In our system's sessions, Claude Haiku~4.5 compared each content-map bullet with the source sentences it cites. Bullets had a mean support of 0.70; 42\% were fully supported and 2.6\% not supported at all. Most of the rest carried the gist, with specifics such as numbers from elsewhere in the source. The final content maps also covered more of the vital nuggets than the final texts of the same sessions (0.34 vs.\ 0.29, $p=.009$; the map judged by Claude Sonnet~5 only).

%% file: Tables/appendix_questionnaires.tex
\begin{table}[!htbp]
  \centering
  \footnotesize
  \setlength{\tabcolsep}{1.5pt}
  \renewcommand{\arraystretch}{1.05}
  \begin{tabular}{>{\raggedright\arraybackslash}p{\dimexpr\linewidth-24pt-4\tabcolsep\relax}>{\raggedleft\arraybackslash}p{24pt}}
    \toprule
    \rowcolor{tabhead}
    \textbf{Item} & \textbf{Mean} \\
    \midrule
    \rowcolor{tabsub}
    \textbf{Overall preference} ($k=2$, $\alpha=0.83$) & $+1.14$ \\
    Which system would you use for your next writing task? & $+1.07$ \\
    Which system was better for the writing tasks in this study? & $+1.21$ \\
    \rowcolor{tabsub}
    \textbf{Source knowledge} ($k=4$, $\alpha=0.77$) & $+0.84$ \\
    Which system allowed you to explore the sources more effectively? & $+0.79$ \\
    Which system enabled you to better understand the sources, for the needs of the writing? & $+0.57$ \\
    Which system engaged you deeper with the source documents? & $+0.50$ \\
    Which system enabled you to better select relevant content from the sources, for the needs of the writing? & $+1.50$ \\
    \rowcolor{tabsub}
    \textbf{Control} ($k=6$, $\alpha=0.70$) & $+1.04$ \\
    With which system did you feel more in control of the information being covered in the canvas? & $+1.14$ \\
    Which system allowed you to more effectively do interesting analyses across the sources? & $+1.21$ \\
    Which system assisted you better in organizing facts across the sources? & $+1.43$ \\
    In which system was it easier for you to overview and monitor the process? & $+0.93$ \\
    Which system's final document better captures the key points you intended to include? & $+0.07$ \\
    Which system better allowed you to verify where a fact originated in the sources? & $+1.43$ \\
    \rowcolor{tabsub}
    \textbf{Trust} ($k=3$, $\alpha=0.68$) & $+0.95$ \\
    Which system made it easier to verify the accuracy of citations? & $+1.14$ \\
    Which system made it easier to catch mistakes or inaccurate facts in automatically generated text? & $+0.93$ \\
    With which system were you more confident that you got a more factually correct final document? & $+0.79$ \\
    \bottomrule
  \end{tabular}
  \caption{Comparative questionnaire items and their mean scores ($-3$ to $+3$; positive favors our system).}
  \label{tab:app-questionnaires}
\end{table}